\pdfoutput=1
\documentclass[]{fairmeta}
\usepackage{amsmath,amssymb,amsfonts}
\usepackage{amsthm}
\usepackage{textcomp}
\usepackage{enumitem}
\usepackage{float}
\usepackage[linesnumbered,ruled,vlined]{algorithm2e}
\usepackage[normalem]{ulem}

\newif\ifshowplaceholders
\showplaceholderstrue
\definecolor{placeholderblue}{RGB}{20,80,210}

\definecolor{placeholdergreen}{RGB}{0,135,60}

\definecolor{placeholderyellow}{RGB}{190,140,0}

\newif\ifshowcomments
\showcommentstrue
\definecolor{commentred}{RGB}{220,0,0}

\newtheorem{definition}{Definition}

\title{Surrogate Choice Shapes Black-Box Optimization Benchmarking Conclusions: An Industrial Case Study}
\author[1,*]{Huanran Li}
\author[1,*]{Zeinab Sadeghipour}
\author[1,*]{Majid Laali}
\author[1]{Sait Cakmak}
\author[1]{Elizabeth Santorella}
\author[2,\dagger]{Maximilian Balandat}
\author[1]{Houssam Nassif}
\affiliation[1]{Meta Platforms, Inc.}
\affiliation[2]{Atomic Machines}
\contribution[*]{Equal contribution}
\contribution[\dagger]{Work done while at Meta}
\abstract{
Surrogate-based benchmarking replaces expensive function evaluations in
black-box optimization (BBO) with a cheap regression model fit to logged
data. But conclusions drawn on the surrogate are useful only if they transfer to the
objective it replaces. Using 585 datasets from industrial
Ads-ranking tuning campaigns, we fit nine surrogate models and compare
Bayesian Optimization (BO) against Random Search (RS) on the induced
objectives, treating the well-documented BO advantage under direct evaluation
as a \emph{diagnostic anchor} for surrogate reliability. Predictive and
ranking fidelity prove \emph{dissociable}: tree-based surrogates generalize
best under cross-validation, yet recover the anchor ordering less reliably
than linear surrogates, whose smooth landscapes match the assumptions of BO's
internal Gaussian Process (GP). Cross-validated accuracy is therefore not sufficient to certify a
surrogate benchmark, and with fewer than 30 samples no surrogate
class we evaluate recovers the anchor consistently. 
Code and data are available \href{https://github.com/facebookresearch/benchmarking-with-surrogates-paper}{\uline{here}}.
}
\date{December 2026}
\correspondence{Huanran Li at \email{huanranli@meta.com}}
\metadata[Venue]{9th Workshop on Benchmarking, Performance Tuning and Optimization for Big Data and Big Models (BPOD 2026), IEEE International Conference on Big Data (BigData 2026)}
\metadata[Copyright]{\copyright~2026 IEEE. Personal use of this material is permitted. Permission from IEEE must be obtained for all other uses, in any current or future media, including reprinting/republishing this material for advertising or promotional purposes, creating new collective works, for resale or redistribution to servers or lists, or reuse of any copyrighted component of this work in other works.}
\hypersetup{
  pdftitle={Surrogate Choice Shapes Black-Box Optimization Benchmarking Conclusions: An Industrial Case Study},
  pdfauthor={Huanran Li, Zeinab Sadeghipour, Majid Laali, Sait Cakmak, Elizabeth Santorella, Maximilian Balandat, Houssam Nassif},
  pdfkeywords={black-box optimization, surrogate benchmarking, Bayesian optimization, performance evaluation, industrial model tuning}
}

\begin{document}
\maketitle

\section{Introduction}
\label{sec:intro}

{Black-box optimization (BBO) is widely used to tune systems whose objectives—such as serving throughput, end-to-end latency, and model quality—have no analytic form and are expensive to measure. Bayesian optimization (BO) is the dominant sample-efficient approach \citep{snoek2012practical,bergstra2011algorithms,hutter2011sequential,shahriari2015taking,frazier2018tutorial}, alongside derivative-free methods such as CMA-ES \citep{hansen2016cma}. Because each evaluation is costly, directly comparing optimizers on these objectives is often impractical: evaluating several algorithms across multiple budgets and random seeds can require thousands of expensive evaluations.
Surrogate-based benchmarking avoids this cost by fitting a cheap regression model to precomputed evaluations or historical tuning logs, and querying the surrogate in place of the true objective \citep{eggensperger2018efficient,eggensperger2021hpobench,Li2027optimalPolicies}. This makes large-scale optimizer sweeps practically free. However, this convenience introduces a dependency that is rarely examined: conclusions drawn from a surrogate benchmark are meaningful only if they transfer to the real objective the surrogate replaces.
Recent evidence suggests this dependency is not merely theoretical: on reinforcement
learning landscapes, tuned surrogates exhibit large errors precisely in the
high-performing regions that drive optimization, and surrogate-derived hyperparameter
analyses diverge sharply from their ground-truth counterparts
\citep{dierkes2025performance}.
}

{This dependency is particularly important for systems tuning. Existing direct-evaluation suites—such as COCO/BBOB \citep{gallagher2009black,hansen2021coco}, HPOLib \citep{eggensperger2015efficient}, the AutoML Benchmark \citep{gijsbers2019open}, and Bayesmark \citep{turner2021bayesian}—cover only a small, fixed set of tasks. These tasks often differ substantially from the systems and models that a given team actually operates. As a result, teams typically build application-specific surrogate benchmarks using whatever data are available, often a limited set of trajectories collected during previous tuning campaigns. They then use these surrogates to choose which optimizer to deploy on production workloads.
Most prior work has focused on improving surrogate accuracy and scalability, rather than understanding how surrogate errors affect the optimizer rankings that the benchmark is ultimately intended to produce. We therefore ask: How do the data collection procedure and the choice of surrogate model shape these rankings?}

{We study this question using $585$ single-objective tuning trajectories from production Ads-ranking campaigns. For each trajectory, we fit nine standard surrogate regressors and construct a benchmark from each surrogate. We then compare Bayesian Optimization ($a_{\text{bo}}$) with Random Search ($a_{\text{rs}}$) on the resulting surrogate objectives.
Because the true optimizer ranking on these tasks is unobservable, we use the well-documented ordering $a_{\text{bo}} > a_{\text{rs}}$ under direct evaluation~\citep{turner2021bayesian} as a \emph{diagnostic anchor}. The intuition is simple: if a surrogate benchmark cannot recover an ordering that is already known to hold under direct evaluation, it is unlikely to be trustworthy for rankings that are not directly observable. This argument is one-sided: failing to recover the anchor is evidence against a surrogate's reliability, while recovering it is necessary but not sufficient evidence of reliability.
}

{Two findings emerge. First, the anchor is recovered reliably only when the training set is sufficiently large ($|\mathcal{D}_f| \ge 30$). With fewer samples, conclusions are unstable across surrogate classes, even when cross-validated accuracy is high.
Second, predictive fidelity (ie. how accurately a surrogate predicts objective values) does not necessarily imply ranking fidelity (ie. how reliably it preserves optimizer rankings). The surrogate family with the \emph{best} cross-validated generalization (tree-based models) recovers the anchor \emph{less} reliably than the family with the \emph{worst} generalization (linear models). This suggests that landscape geometry, and its compatibility with the optimizer's inductive biases, is an independent factor. Thus, fidelity metrics such as $R^2$ and MAPE are necessary but not sufficient for establishing that a surrogate benchmark is trustworthy.
}

\section{Related Work}
\label{sec:background}
Surrogate-driven benchmarking in black-box optimization (BBO) intersects two key areas: algorithm advancement and standardized evaluation protocols. This section situates our work by reviewing foundational BBO methods—ranging from classical Bayesian and evolutionary approaches to modern scalable variants—and discussing how surrogate objectives enable large-scale experimentation. We specifically examine the conditions under which algorithm rankings remain stable or become inconsistent under surrogate-driven evaluation.

\subsection{Black-Box Optimization}

Black-box optimization (BBO) has been widely studied in machine learning and operations research, with emphasis on hyperparameter optimization for modern models. Early approaches focused on Bayesian optimization, which uses probabilistic surrogates to guide exploration. \citet{snoek2012practical} demonstrated the effectiveness of Gaussian-process–based Bayesian optimization for machine learning algorithms, while \citet{bergstra2011algorithms} introduced the Tree-structured Parzen Estimator (TPE) as a scalable density-estimation alternative. SMAC \citep{hutter2011sequential} further extended Bayesian optimization to categorical and conditional spaces using random-forest surrogates. Comprehensive surveys such as \citet{shahriari2015taking} and \citet{frazier2018tutorial} provide detailed overviews of these methods, highlighting their trade-offs in terms of sample efficiency, scalability, and suitability for different problems. Beyond Bayesian methods, derivative-free optimization techniques have played an important role. Classical approaches such as Nelder–Mead simplex \citep{nelder1965simplex}, BOBYQA \citep{powell2009bobyqa}, and evolutionary strategies like CMA-ES \citep{hansen2016cma} remain strong baselines for continuous optimization problems where gradients are unavailable.

\subsection{Benchmarking in Black-Box Optimization}
Early benchmarking in black-box optimization used fixed collections of analytic or simulation-based functions. In continuous optimization, the COCO platform and its BBOB suites \citep{gallagher2009black,hansen2021coco} established widely adopted benchmarks spanning noiseless and noisy functions, together with standardized evaluation protocols and automated reporting tools. 
In machine learning settings, direct-evaluation benchmarking extended to hyperparameter optimization via libraries such as HPOLib \citep{eggensperger2015efficient}, and later to end-to-end AutoML systems through platforms such as the AutoML Benchmark \citep{gijsbers2019open} and Bayesmark \citep{turner2021bayesian}. These benchmarks emphasize reproducibility and comparability by fixing datasets, evaluation budgets, and experimental protocols, thereby providing a common reference point for empirical evaluation.
{However, direct-evaluation benchmarks are inherently selective. Real-world black-box optimization problems vary widely across application domains, data regimes, noise levels, and structural properties, and no single benchmark suite can realistically capture this diversity. As a result, conclusions drawn from a fixed set of benchmark problems may fail to generalize beyond the specific regimes those benchmarks represent. }

To reduce the computational burden of repeated objective evaluations, more recent work has increasingly relied on surrogate-based benchmarking. In this paradigm, expensive objective functions are approximated using regression models trained on precomputed evaluations, historical logs, or prior optimization trajectories. Frameworks such as HPOLib and its extensions \citep{eggensperger2018efficient,eggensperger2021hpobench}, as well as HPOBench \citep{eggensperger2021hpobench}, make it possible to perform large-scale benchmarking by replacing costly objective evaluations with fast surrogate queries. 
{Surrogate-based benchmarks are especially appealing in industrial contexts, where optimization problems are encountered repeatedly and historical data can support application-specific benchmark construction. However, this flexibility introduces a key challenge: benchmarking outcomes become dependent on surrogate modeling choices. In particular, the reliability of algorithm comparisons depends on the surrogate model class, the amount of training data, and the surrogate’s ability to generalize beyond observed samples. While prior work has focused on improving surrogate accuracy or scalability, far less attention has been paid to how surrogate approximation error propagates to downstream benchmarking conclusions.}

\section{Formal Problem Setting}
\label{sec:formalism}
This section formalizes our surrogate-based benchmarking framework. We define a distribution over expensive optimization problems and introduce surrogate models as scalable proxies learned from limited data. By formalizing algorithm performance through a merit function and focusing on ranking as the primary objective, we establish the setting for analyzing how surrogate fidelity and data limitations impact benchmarking reliability.

\subsection{Optimization Problem}
\begin{definition}
Let $\mathcal{P}$ denote a distribution over optimization problems. A draw
$p \sim \mathcal{P}$
yields a problem instance
$p = (\mathcal{S}, f, B),$
where $\mathcal{S}$ is the search space, $f : \mathcal{S} \to \mathbb{R}$ is a costly-to-evaluate objective function (e.g. computing metric after training large-scale networks), and $B \in \mathbb{N}$ is an evaluation budget. 
\end{definition}
For a given realization $p$, the goal is to maximize $f$ over $\mathcal{S}$ using at most $B$ function evaluations.
Directly evaluating and comparing optimization algorithms on problems drawn from $\mathcal{P}$ is often computationally prohibitive due to the high cost of evaluating $f$. To enable scalable benchmarking,  we replace the expensive objective functions with surrogate optimization problems, in which the objective is given by a cheap-to-evaluate surrogate model that approximates $f$ on $\mathcal{S}$.

\begin{definition}
Let $\mathcal{G}$ denote the class of surrogate models under consideration.  A surrogate problem
$p_{\text{sg}} \in \mathcal{P}_{\text{sg}}$
is a triple
$
p_{\text{sg}} = (\mathcal{S}, g, B),
$
where $g \in \mathcal{G}: \mathcal{S} \to \mathbb{R}$ is a cheap-to-evaluate surrogate objective function (e.g. linear regression model or decision tree).    
\end{definition}

The surrogate objective is learned from a finite dataset of observations collected from the true objective function $f$. Specifically, let
$\mathcal{D}_f := \{(x_i, f(x_i))\}_{i=1}^N$
denote a dataset obtained from prior experiments, historical logs, or preliminary runs on $f$.
We denote by $g^{\mathcal{D}_f}$ the surrogate model trained on $\mathcal{D}_f$, and denote the instantiated surrogate optimization problem as
$
p_{\text{sg}}^{\mathcal{D}_f} := (\mathcal{S}, g^{\mathcal{D}_f}, B).
$

To assess the quality of a surrogate model, we consider its empirical risk $\widehat{\mathcal L}(f,g^{\mathcal D_f})$, defined as the discrepancy between the surrogate predictions and the true objective values over the observed dataset $\mathcal{D}_f$.
A smaller empirical risk indicates that the surrogate more faithfully reproduces the behavior of $f$ on the available data. This empirical measure serves as a practical proxy for the surrogate’s overall approximation quality and provides an initial indication of how reliably the surrogate may reflect the structure of the underlying objective across the search space $\mathcal{S}$.

\subsection{Algorithm Ranking}

While surrogate objectives enable efficient evaluation in place of the true objective function, the ultimate goal of benchmarking is to assess and compare optimization algorithms. To formalize algorithm comparison in this setting, we introduce a merit function that maps each algorithm–problem pair to a scalar performance value for algorithm rankings.

\begin{definition}
Let $\mathcal{A}$ denote the set of algorithms under consideration, and let the {merit function}
$
m : \mathcal{P} \times \mathcal{A} \to \mathbb{R}
$
quantify the performance of algorithm $a \in \mathcal{A}$ on problem instance $p \in \mathcal{P}$. The merit function may encode various performance criteria, including the final objective value attained within budget $B$ or cumulative performance measures over time (e.g., the area under the optimization curve). 
\end{definition}

For a given problem instance $p$, the merit function induces an algorithm ranking order $\mathcal{R}(p)$ via the collection
$
\bigl\{ m(p, a) : \forall a \in \mathcal{A} \bigr\}.
$
Given only a finite set of observations $\mathcal{D}_f$ from the true objective, surrogate modeling is used to approximate this ranking. 
{We posit that given problem distribution $\mathcal{P}$, there exist constants $(\tilde{\mathcal{L}}, \tilde{N}, \mathcal{G})$ such that, for any problem instance $p \sim \mathcal{P}$, all surrogate models $g \in \mathcal{G}$ trained on a dataset $\mathcal{D}_f$ with $|\mathcal{D}_f| \ge \tilde{N}$ and achieving generalization error $\mathcal{L}(f, g^{\mathcal{D}_f}) \le \tilde{\mathcal{L}}$, the induced algorithm ranking satisfies
$
\mathcal{R}\left(p^{\mathcal{D}_f}_{\mathrm{sg}}\right) = \mathcal{R}(p).
$
}

However, since $\mathcal{R}(p)$ is typically unavailable in practice, the central question becomes how different surrogated optimization problem $p_{\text{sg}}^{\mathcal{D}_f}$ affect the resulting ranking of algorithms in $\mathcal{A}$.
Specifically, we study how the following factors influence the ranking $\mathcal{R}(p_{\text{sg}}^{\mathcal{D}_f})$ induced by surrogate benchmarks: (1) the choice of surrogate model $g$; (2) the size of the training dataset $\mathcal{D}_f$; (3) the generalization error $\mathcal{L}(f, g^{\mathcal{D}_f})$ of the surrogate.

\section{Experiment Setup}

\subsection{Surrogate Models}
We select surrogates that are robust under limited data, cheap to fit, and
complexity-controlled to limit overfitting. Prior work
\citep{hutter2014algorithm, eggensperger2015efficient,
eggensperger2018efficient} identifies Random Forests and Gaussian Process
(GP) regression as the strongest general-purpose surrogates for preserving
configuration rank-orderings, though at dataset sizes ($\sim 10^3$ samples)
well above the regime we study. Our aim is not to construct an optimal
surrogate benchmark---we take that to be unachievable---but to characterize
how surrogate choice shapes the conclusions such benchmarks produce when data
is limited and imperfect. We consider nine models with scikit-learn defaults
(no surrogate hyperparameter tuning, which is infeasible at these dataset
sizes) across three families: \textbf{linear} (Linear Regression, Lasso,
Ridge), \textbf{tree-based} (Random Forest, Gradient Boosted Regression), and
\textbf{kernel-based} (Support Vector Regression and Kernel Ridge Regression,
each with an RBF or polynomial kernel).

\subsection{Fidelity Metrics}
\label{sec:metrics}

Optimization trajectories across different tasks vary substantially in the
magnitude and dynamic range of their objective values. Scale-dependent error
metrics therefore introduce systematic bias, disproportionately penalizing
surrogates on datasets with larger objective ranges. We adopt two
scale-independent metrics, evaluated using 5-fold cross-validation.

The $R^2$ score measures normalized goodness-of-fit
relative to a mean-prediction baseline,
\[
\begin{aligned}
R^2(f,g^{\mathcal D_f}) &= 1 - \frac{\sum_{i=1}^{|\mathcal{D}_f|} \left( f(x_i) - g^{\mathcal{D}_f}(x_i)\right)^2}{\sum_{i=1}^{|\mathcal{D}_f|} \left(f(x_i)  - \bar{f}\right)^2},
\\[4pt]
\overline{f} &= \frac{1}{|\mathcal{D}_f|} \sum_{i=1}^{|\mathcal{D}_f|} f(x_i).
\end{aligned}
\]
capturing how much variance is explained in a way that is invariant to
affine rescaling of the objective. Mean absolute percentage error
complements it by quantifying relative prediction error,
\[
\text{MAPE}(f,g^{\mathcal D_f}) = \frac{1}{|\mathcal{D}_f|} \sum_{i=1}^{|\mathcal{D}_f|} \left| \frac{f(x_i) - g^{\mathcal{D}_f}(x_i)}{f(x_i)} \right|,
\]
which is directly interpretable as an average percentage deviation and
remains invariant to multiplicative scaling. Both metrics are computed on
held-out folds.

\subsection{Datasets and Partitions}
We assemble $585$ single-objective datasets from BBO trajectories logged under
budget constraints in production experiments~\citep{Malmir2026BeyondIPS}. Each pairs anonymized
hyperparameter configurations for industrial Ads-ranking models with a single
metric---normalized entropy loss (NE) or serving throughput in queries per
second (QPS)~\citep{Malmir2026ImpressionShare}. These logs are predominantly small: most
trajectories contain fewer than $30$ trials.
To separate the effects of surrogate generalization error and available
training data, we partition on two thresholds as in the differential prediction literature~\citep{LDP-BN, SAYL, AyvaciAging}: a dataset
is \textbf{high-fidelity} if $R^2 \ge 0.5$ and
$\text{MAPE} \le 5\%$, and \textbf{large} if
$|\mathcal D_f| \ge 30$. This yields \textbf{P0} (both criteria, $15$
datasets), \textbf{P1} (fidelity only, $38$), \textbf{P2} (size only, $46$),
and \textbf{P3} (neither, $486$). The thresholds are chosen so that P0
retains a usable sample of datasets whose surrogates capture the objective
well, against which the low-resource partitions P1--P3 can be compared.

\subsection{Optimization Algorithms and Test Protocol}
We benchmark Random Search ($a_{\text{rs}}$), a robust reference making
minimal assumptions about the landscape, against Bayesian Optimization
($a_{\text{bo}}$), implemented with Ax \citep{olson2025ax} and configured with
$5$ random initialization trials. Under direct evaluation $a_{\text{bo}}$ is
generally reported to outperform $a_{\text{rs}}$ at comparable budgets
\citep{turner2021bayesian}, which is precisely what makes the pair usable as
our diagnostic anchor. To avoid inductive-bias leakage, the kernels inside
$a_{\text{bo}}$ are distinct from those of our benchmark surrogates, and we
exclude GP surrogates from the benchmark entirely: instantiating the
benchmark objective from $a_{\text{bo}}$'s own model family would grant it an
implicit advantage.

{
\textbf{Setup and notation.} A problem instance is $p=(\mathcal{S},f,B)$, where $\mathcal{S}$ is the search space, $f$ is the expensive objective, and $B$ is the evaluation budget. Given observations $\mathcal{D}_f=\{(x_i,f(x_i))\}_{i=1}^{N}$ from prior campaigns, a surrogate benchmark replaces $f$ with a regression model $g^{\mathcal{D}_f}$, yielding the cheap problem $p_{\mathrm{sg}}=(\mathcal{S},g^{\mathcal{D}_f},B)$. For each algorithm--problem pair $(p_{\mathrm{sg}},a)$ and seed $\omega$, we record the best-so-far trajectory
$\hat m_t(p_{\mathrm{sg}},a,\omega)=\min_{1\le s\le t}g(x^a_s(\omega))$ for $t=1,\dots,B$, with $B=30$ ($\max$ for maximization objectives). We then apply a one-sided paired $t$-test comparing $a_{\text{bo}}$ and $a_{\text{rs}}$ across 30 seeds (Algorithm~\ref{t-test-algo}), and aggregate the results within each partition. This merit function $\hat m$ induces an algorithm ranking $\hat{\mathcal{R}}(p_{\mathrm{sg}})$ over the algorithms $\mathcal{A}$ under test. The true ranking $\mathcal{R}(p)$ is unobserved; we therefore ask when $\hat{\mathcal{R}}(p_{\mathrm{sg}})$ can be trusted as its proxy, as a function of surrogate model class, $|\mathcal{D}_f|$, and generalization error.
}

\begin{algorithm}[t]
\caption{One-sided Pairwise T-test}
\label{t-test-algo}
\SetAlgoNlRelativeSize{0}
\SetAlgoNlRelativeSize{0}
\SetKwInOut{Input}{Input}
\SetKwInOut{Output}{Output}
\SetKwFunction{BOvsRandom}{BOvsRandom}
\SetKwProg{Fn}{Function}{}{end}
\SetKwIF{If}{ElseIf}{Else}{if}{then}{else if}{else}{end}
\SetKwFor{For}{for}{do}{end}
\SetKwRepeat{Repeat}{repeat}{until}
\SetKwBlock{Begin}{begin}{end}
\SetKwComment{Comment}{$\triangleright$\ }{}
\SetKwData{True}{true}
\SetKwData{False}{false}
\SetKw{KwBy}{by}
\SetKw{KwTo}{to}
\SetKw{KwRet}{return}

\vspace{0.5em}
\Input{BO and Random optimization traces $\mathbf{B}, \mathbf{R} \in\mathbb{R}^{N \times T}$, where $N$ denotes number of replications and $T$ denotes number of iterations (trials).}
\Output{Conclusions $\mathbf{c} \in \{0,1\}^T$ indicating if BO is significantly better than Random at each iteration.}
\vspace{0.5em}\vspace{0.5em}

\For{each iteration $t$}{
    Extract objective values for all replications:\\
    \Indp $\mathbf{b} \gets \mathbf{B}[:, t]$\\
    $\mathbf{r} \gets \mathbf{R}[:, t]$\\
    \Indm
    Compute pairwise differences:\\
    \Indp $\mathbf{d}[i] = \mathbf{b}[i] - \mathbf{r}[i]$, $\forall i$\\
    \Indm
    Perform one-sided t-test between $\mathbf{d}$ and zero vector of size $N$:\\
    \If{$p < 0.05$}{
        BO is significantly better than Random at iteration $t$\\
        $\mathbf{c}[t] \gets 1$\\
    }
    \Else{
        $\mathbf{c}[t] \gets 0$\\
    }
}

\KwRet $\mathbf{c}$\\

\vspace{0.5em}

\end{algorithm}

\section{Results}
\label{sec:surrogate_model_performance}
\subsection{Surrogate Model Performance}
\begin{figure*}[t]
    \centering
    \setlength{\tabcolsep}{1pt}
    \begin{tabular}{c|c|c}
    \toprule
         Small ($|\mathcal{D}_f| \in [0,9]$) & Medium ($|\mathcal{D}_f| \in [10,29]$) & Large ($|\mathcal{D}_f| \geq 30$) \\ \midrule
         \includegraphics[height=0.2\linewidth, trim = {0 0 0 1.1cm}, clip]{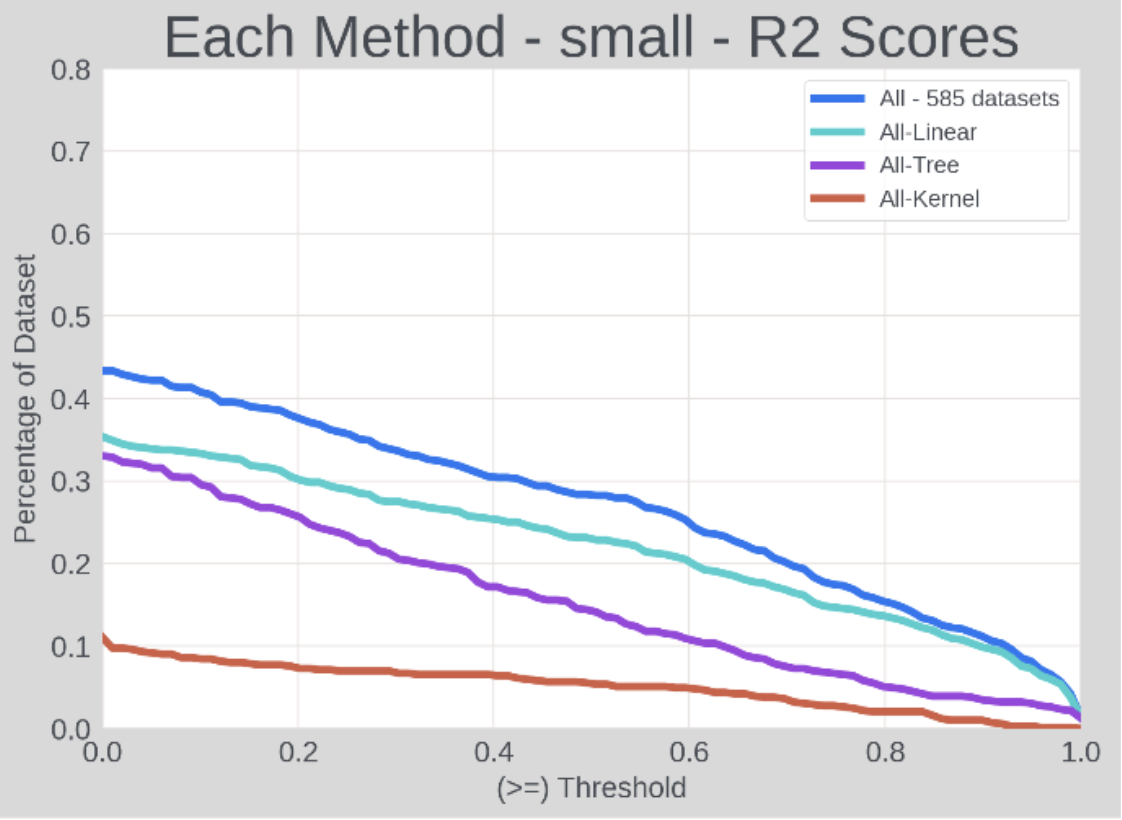} &
         \includegraphics[height=0.2\linewidth, trim = {0 0 0 1.1cm}, clip]{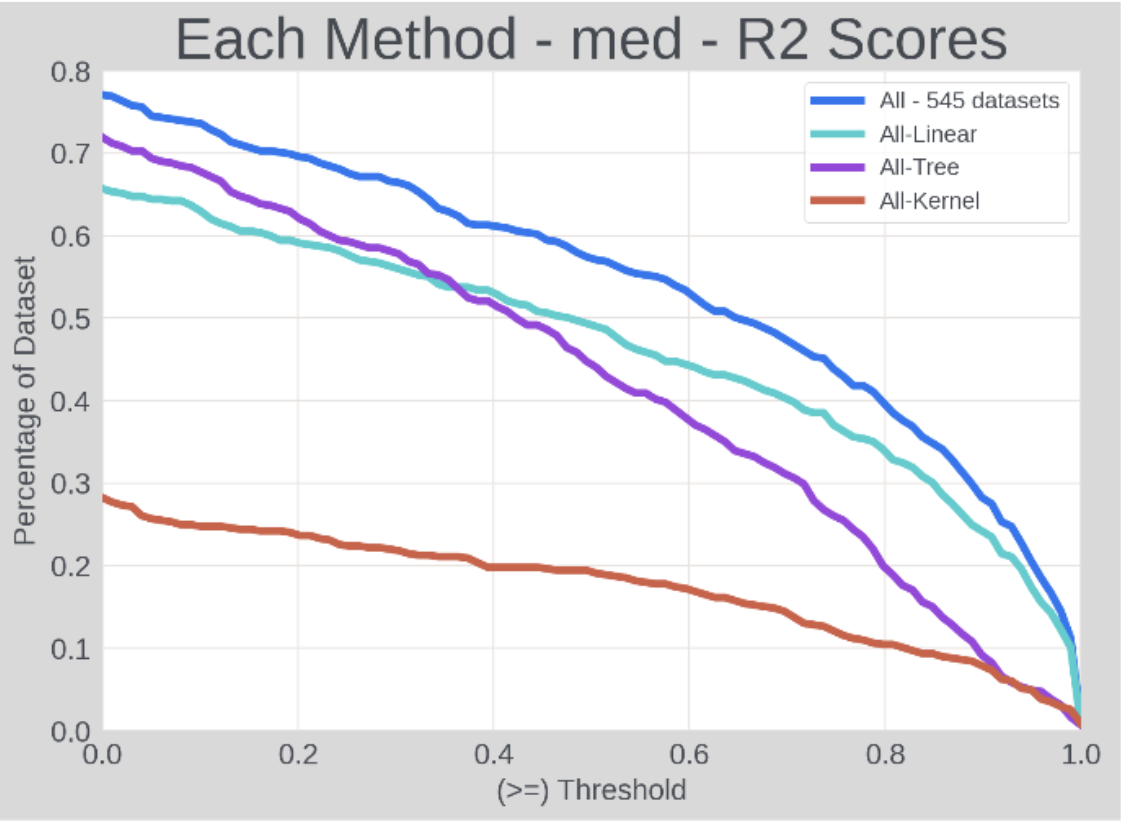} &
         \includegraphics[height=0.2\linewidth, trim = {0 0 0 1.1cm}, clip]{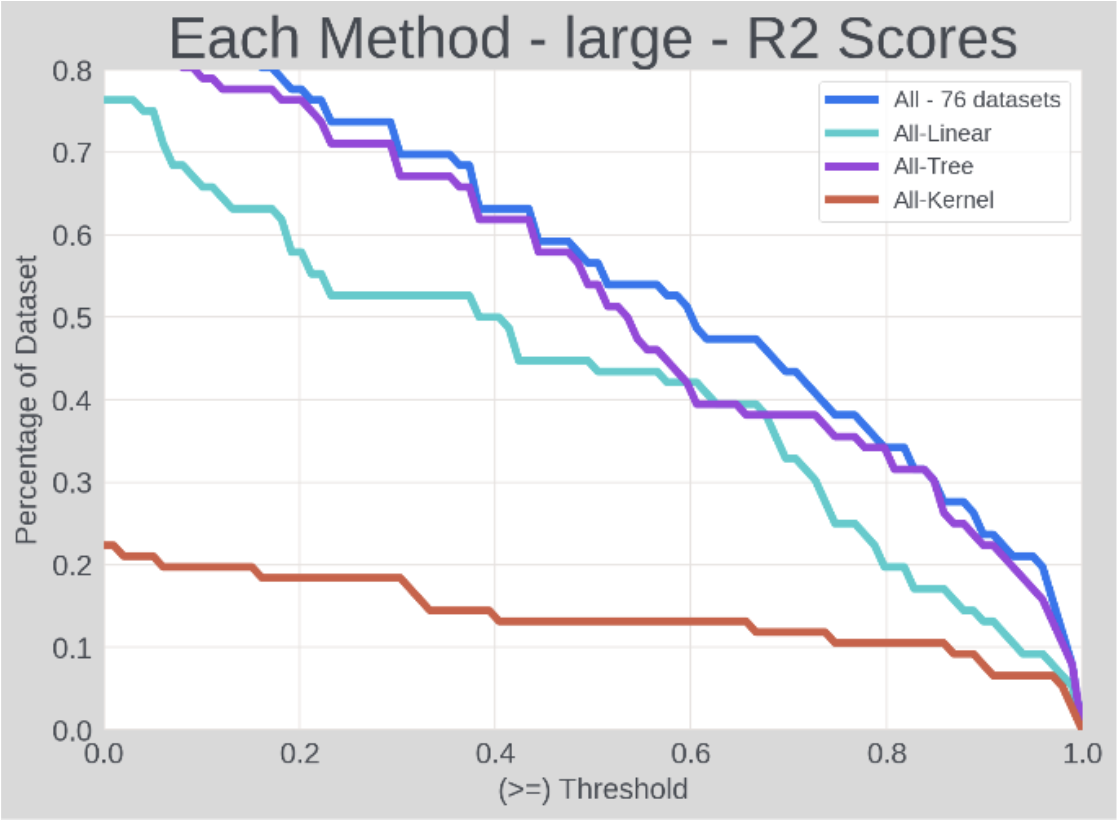}\\
         \bottomrule
    \end{tabular}
    \caption{Surrogate generalization across dataset sizes, reported on held-out
folds of $\mathcal{D}_f$. For each dataset
we select the best-performing surrogate within a model family and report the
fraction of datasets ($y$ axis) whose cross-validated $R^2$ meets the threshold on the $x$ axis. \textbf{All-Linear},
\textbf{All-Tree}, and \textbf{All-Kernel} denote the best surrogate within
the linear, tree-based, and kernel-based families; \textbf{All-Surrogates}
denotes the best across all nine models. Corresponding $\text{MAPE}$ results appear in
Figure~\ref{fig:mape_performance}.}
    \label{fig:surrogate_performance}

\end{figure*}

\begin{figure*}[t]
    \centering
    \setlength{\tabcolsep}{1pt}
    \begin{tabular}{c|c|c}
    \toprule
         Small ($|\mathcal{D}_f| \in [0,9]$) & Medium ($|\mathcal{D}_f| \in [10,29]$) & Large ($|\mathcal{D}_f| \geq 30$) \\ \midrule
         \includegraphics[height=0.2\linewidth, trim = {0 0 0 0.8cm}, clip]{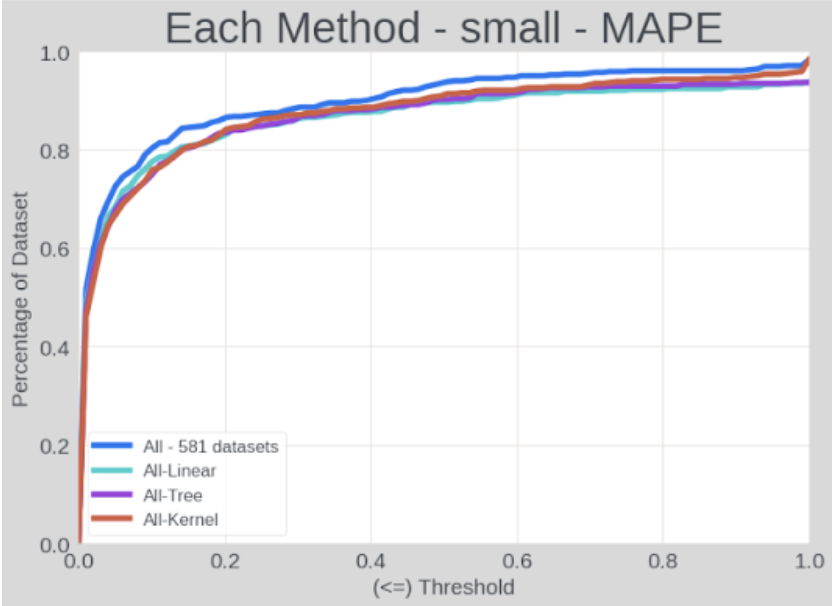} &
         \includegraphics[height=0.2\linewidth, trim = {0 0 0 0.8cm}, clip]{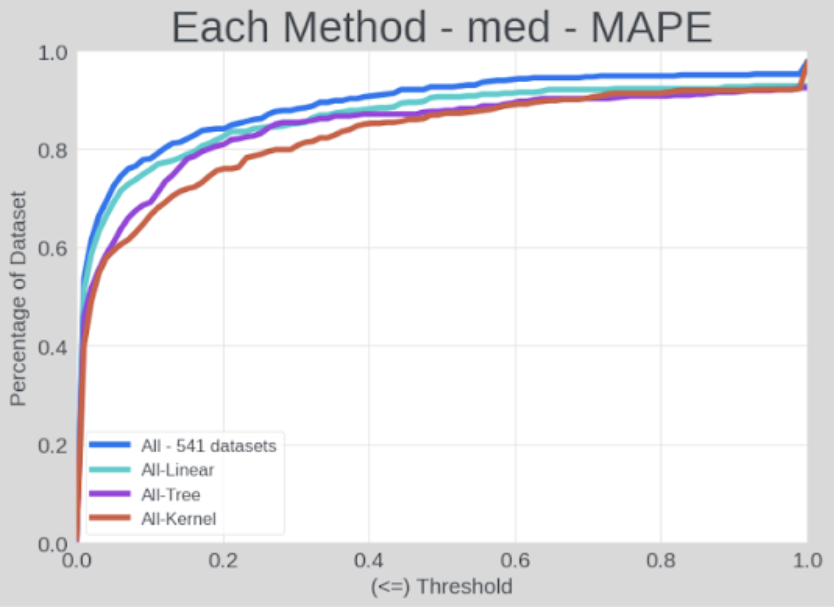} &
         \includegraphics[height=0.2\linewidth, trim = {0 0 0 0.8cm}, clip]{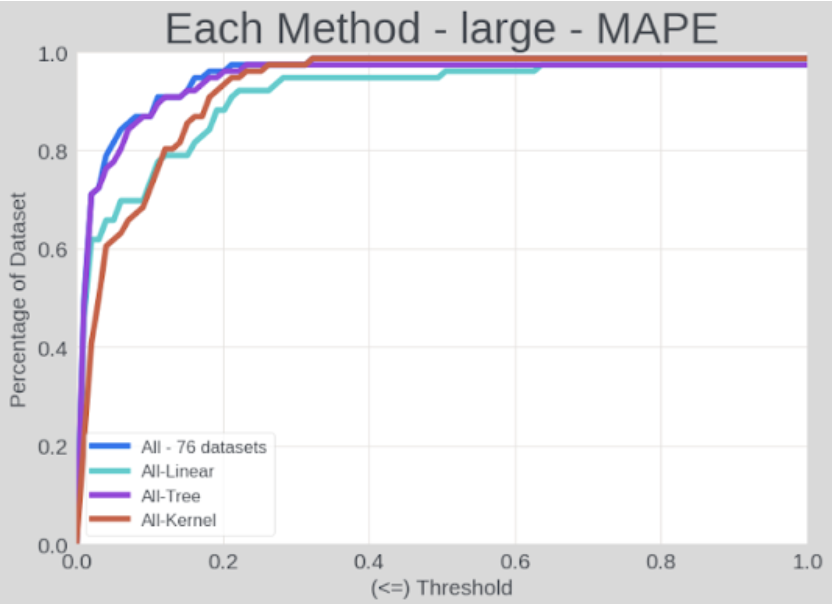}\\
         \bottomrule
    \end{tabular}
    \caption{Surrogate generalization measured by $\widehat{\mathcal
L}_{\text{MAPE}}$, plotted as in
Figure~\ref{fig:surrogate_performance}. The fraction of datasets meeting
each MAPE threshold follows the same qualitative pattern as
$R^2$: fidelity improves with $|\mathcal{D}_f|$, and
tree-based surrogates lead for $|\mathcal{D}_f| \ge 10$.}
    \label{fig:mape_performance}
\end{figure*}

We assess surrogate generalization by 5-fold cross-validation on each
dataset. Figure~\ref{fig:surrogate_performance} reports, per size bin, the
fraction of datasets whose best surrogate within a model family meets a given
fidelity threshold. Fidelity improves markedly with more observations: in the
large-data regime over half of the datasets achieve ${R^2}>0.5$, whereas trajectories with fewer than $10$ trials rarely yield
surrogates that generalize reliably. Across surrogate classes, tree-based
models attain the highest fidelity over most of the threshold range once
$|\mathcal{D}_f| \ge 10$, though kernel-based models are competitive at the
most stringent $R^2$ thresholds in the medium-data regime. This is broadly consistent with
prior AutoML findings \citep{hutter2014algorithm, eggensperger2015efficient,
eggensperger2018efficient}. The same pattern holds under ${\text{MAPE}}$ (Figure~\ref{fig:mape_performance}).

\subsection{Benchmarking Outcomes}
\label{sec:benchmarking_outcomes}
\begin{figure*}[t]
    \centering
    \setlength{\tabcolsep}{0.5pt} 
    \begin{tabular}{c|c|c|c}
        \toprule
        \multicolumn{4}{c}{Fraction of datasets where BO significantly outperforms RS}
        \\ \midrule
        \includegraphics[height=0.19\linewidth, trim = {0cm 0cm 0.3cm 0cm}, clip]{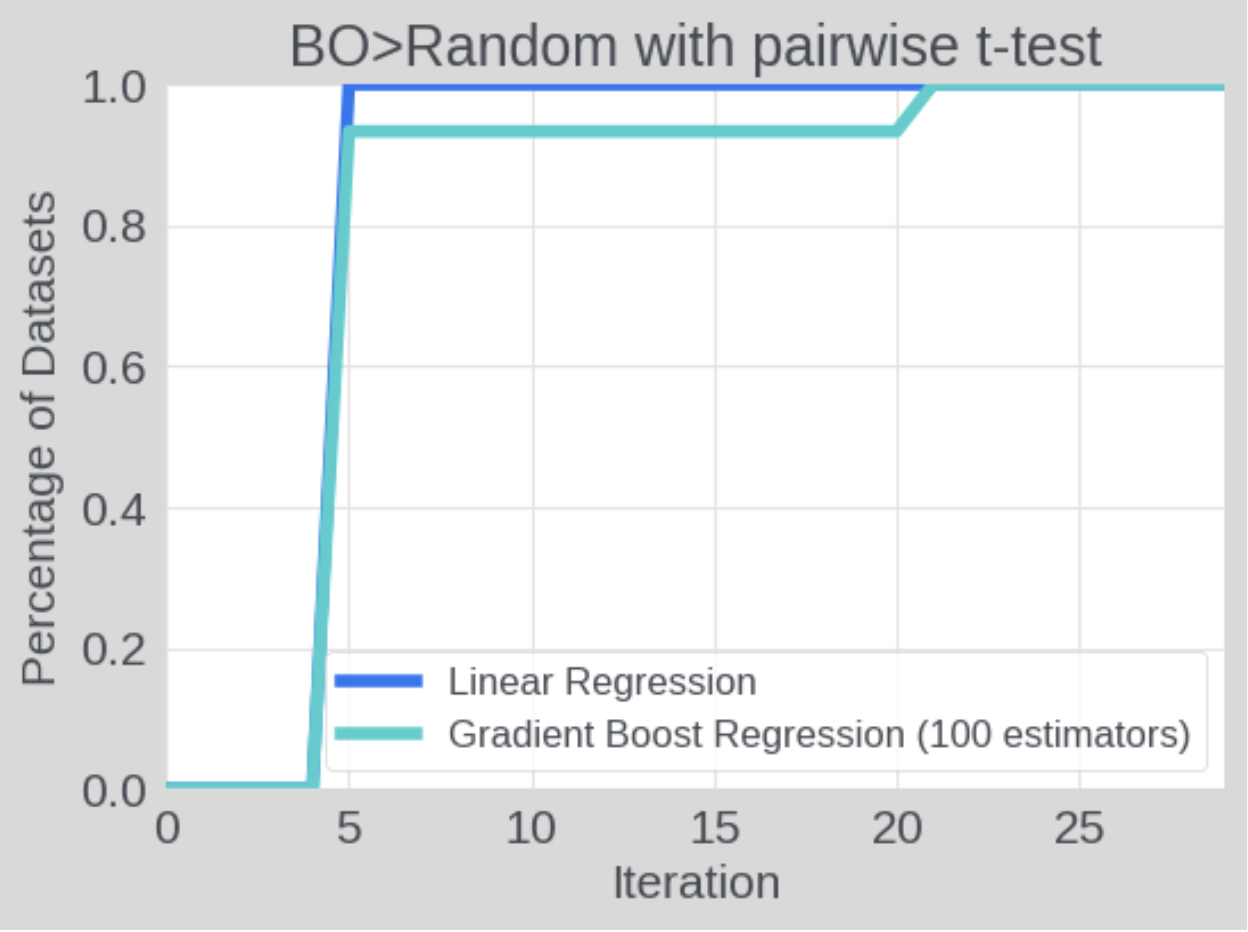}&
        \includegraphics[height=0.19\linewidth, trim = {1.3cm 0cm 0.3cm 0cm}, clip]{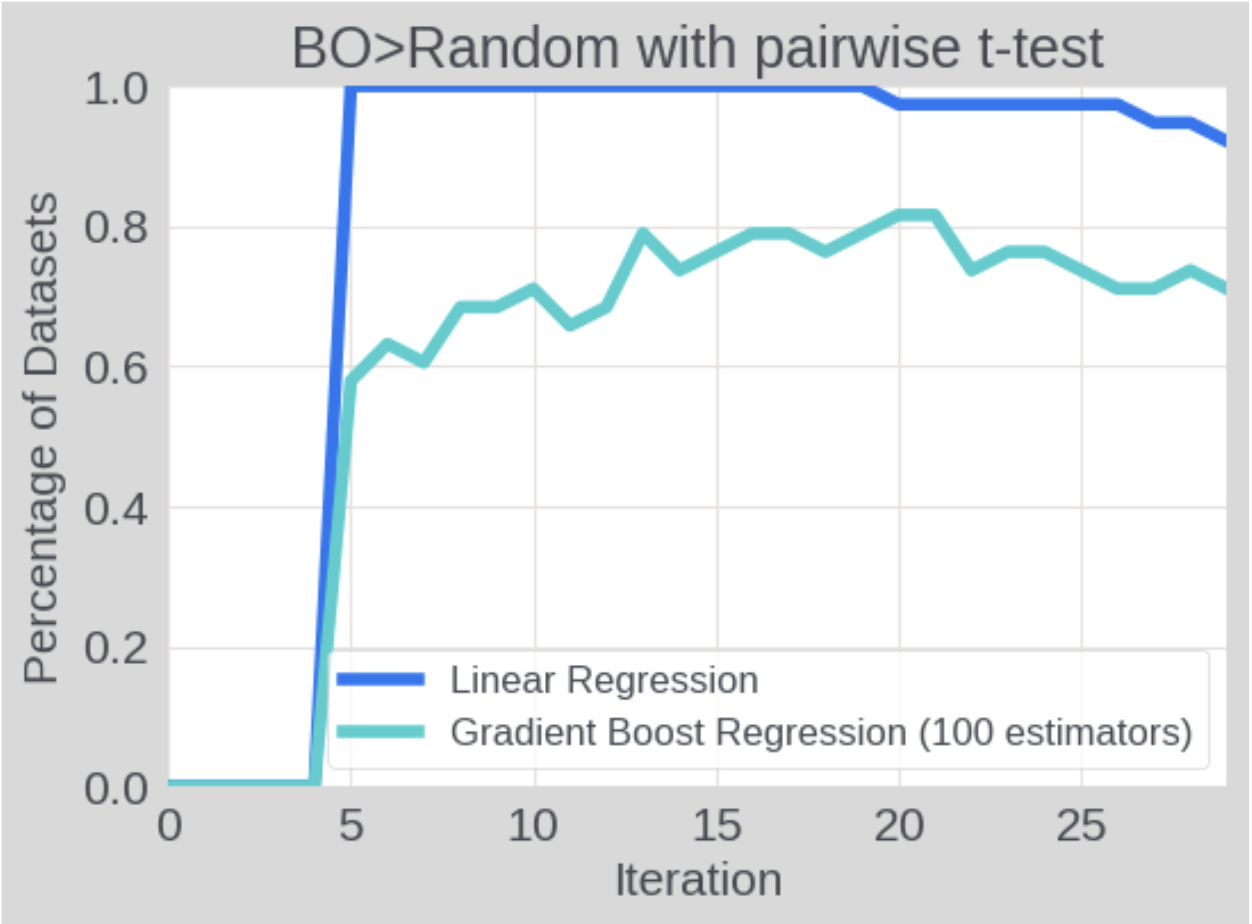}& 
        \includegraphics[height=0.19\linewidth, trim = {1.3cm 0cm 0.3cm 0cm}, clip]{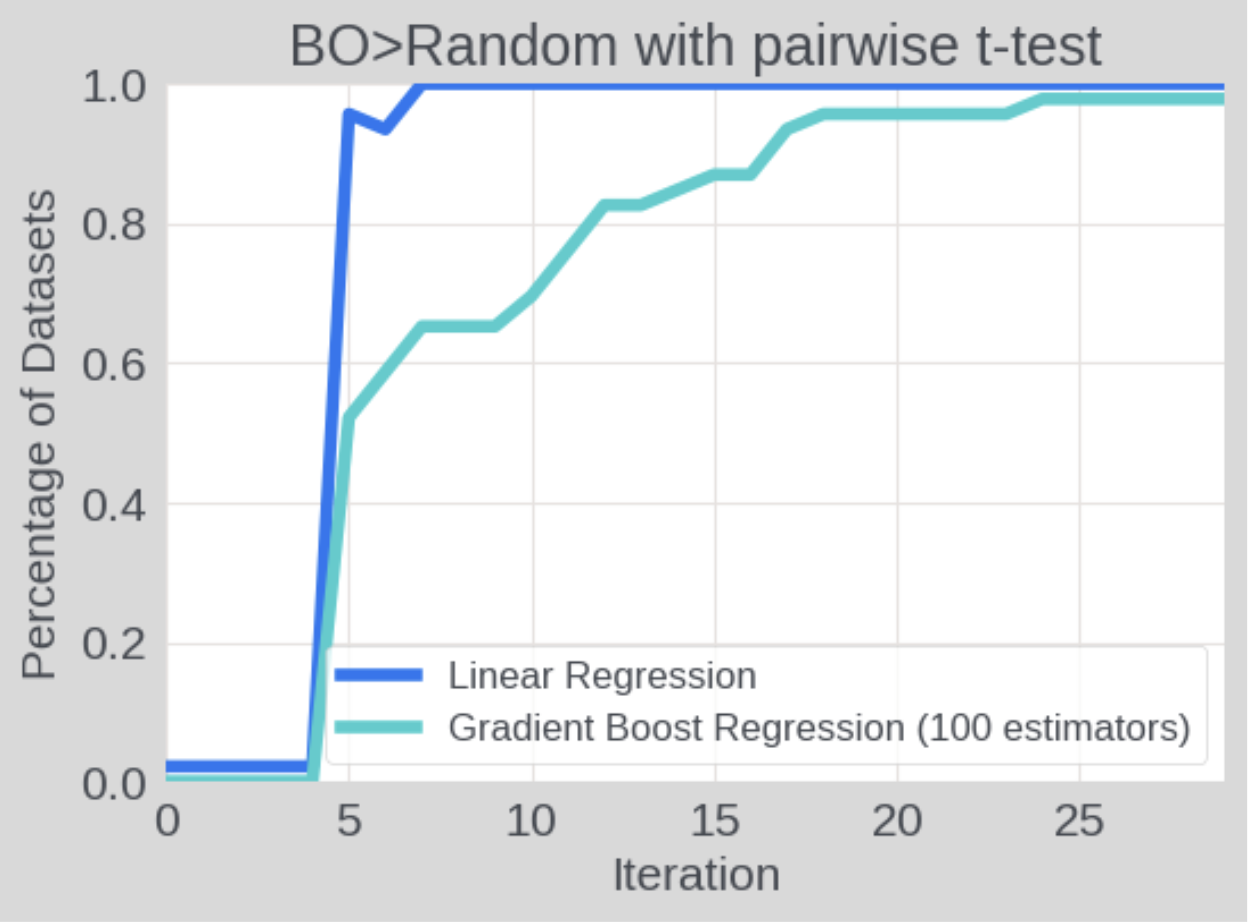}&
        \includegraphics[height=0.19\linewidth, trim = {1.3cm 0cm 0.3cm 0cm}, clip]{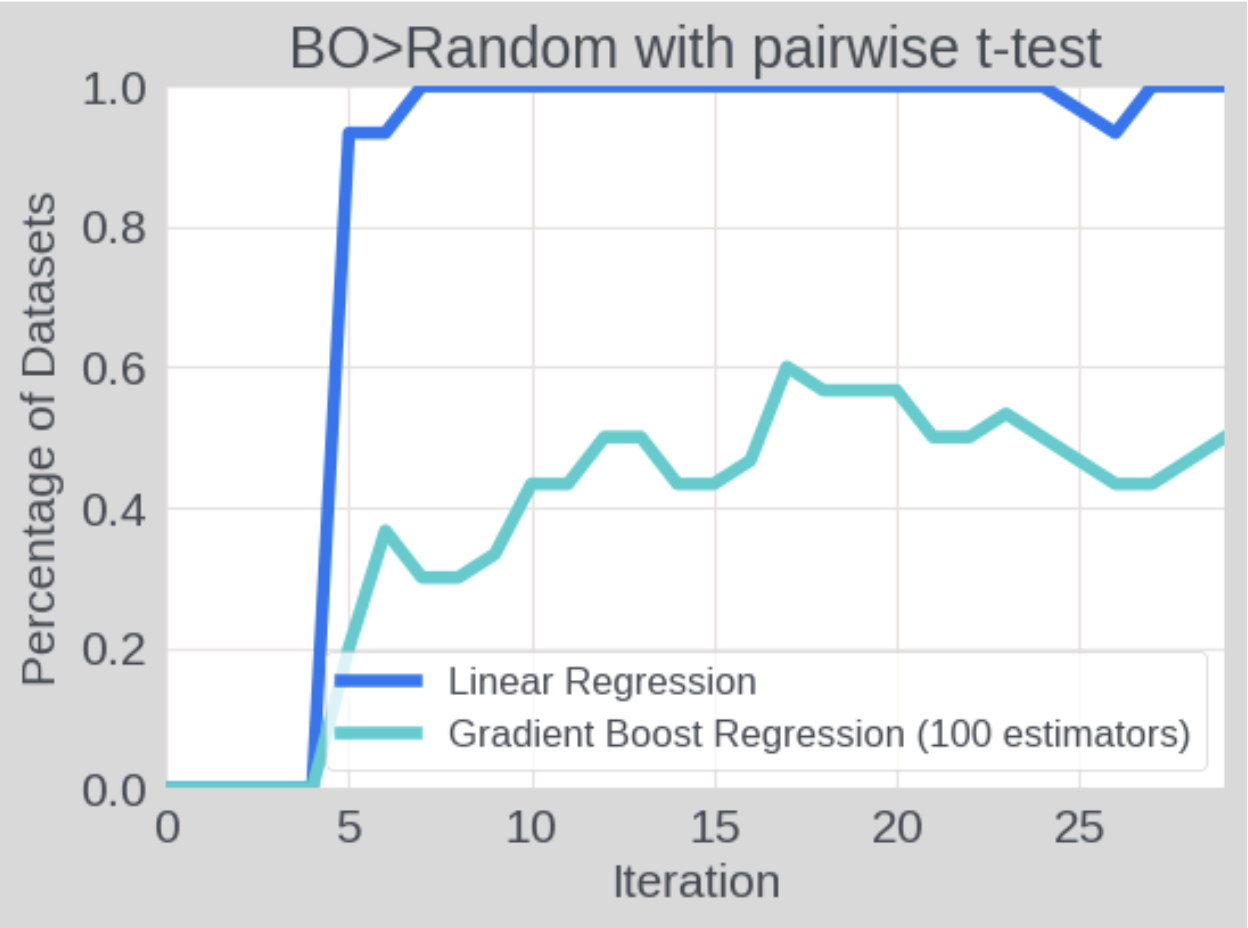}\\
        P0: 15 Datasets & P1: 38 Datasets & P2: 46 Datasets & P3: 486 Datasets\\ 
        $N \geq 30$ & $N<30$ & $N \geq 30$ & $N<30$ \\ 
        \hline
        \multicolumn{2}{c}{$R^2 \geq 0.5 \; \; \text{and} \;\; \text{MAPE} \leq 5\%$} & 
        \multicolumn{2}{|c}{$R^2 < 0.5 \; \; \text{or} \;\; \text{MAPE} > 5\%$} \\
        \bottomrule
    \end{tabular}
    \caption{Benchmarking outcomes by dataset partition with one-sided paired $t$-test on best-so-far objective values over $B=30$ surrogate evaluations. {$a_{\text{bo}}$ coincides with $a_{\text{rs}}$ over the first $5$ evaluations by construction, as we configure these as random initialization.}}

    \label{fig:benchmarking_result}

\end{figure*}

We now compare $a_{\text{bo}}$ against $a_{\text{rs}}$ within each partition
under two representative surrogates, Linear Regression ($g_{lr}$) and
Gradient Boosted Regression ($g_{gbr}$), the best performers in the linear and
tree-based families (Figure~\ref{fig:benchmarking_result}).
\begin{itemize}
    \item \textbf{Gradient-Boosted Regression Surrogates.} $a_{\text{bo}}$ achieves better empirical merit values $\hat m_B(p_{\mathrm{sg}}, a_{\text{bo}}, \omega)$ than $a_{\text{rs}}$, in the majority of P0, P1, and P2 datasets, with the advantage being most consistent in P0, where both dataset size and surrogate fidelity are high. When either factor degrades—small sample sizes (P1) or high generalization error (P2)—$a_{\text{bo}}$’s advantage weakens and $a_{\text{rs}}$ occasionally performs comparably. {In P3 datasets, which fail both criteria, neither algorithm consistently dominates under $g_{gbr}$.}

    {\item \textbf{Linear Regression Surrogates.} In contrast, $a_{\text{bo}}$
    significantly outperforms $a_{\text{rs}}$ on almost all datasets under
    $g_{lr}$, and---notably---this holds nearly uniformly across all four
    partitions, including P3. Because linear surrogates induce smooth,
    low-curvature landscapes, $a_{\text{bo}}$'s exploitation of gradient-like
    structure yields a consistent advantage regardless of how well
    $g_{lr}$ fits the underlying objective.}
    
\end{itemize}

{
Taken together, Figures~\ref{fig:surrogate_performance} and~\ref{fig:benchmarking_result} reveal a clear gap between predictive fidelity and ranking fidelity. We call a surrogate predictively faithful if it has low cross-validated generalization error, and rank faithful if it preserves the ordering of algorithms on the true objective. Tree-based surrogates are the most predictively faithful once $|\mathcal{D}_f| \ge 10$, yet $g_{gbr}$ recovers the anchor \emph{less} reliably than $g_{lr}$, the least predictively faithful family. Across surrogate families, the two notions of fidelity move in opposite directions.
The difference appears to stem from landscape geometry rather than prediction accuracy. The piecewise-constant, discontinuous surfaces induced by $g_{gbr}$ conflict with the smoothness assumptions of the GP used by $a_{\text{bo}}$, destabilizing its advantage. In contrast, $g_{lr}$ produces smooth surfaces that better match these assumptions and preserves the advantage despite poorer predictions. 
Thus, cross-validated metrics are useful sanity checks but do not certify rank fidelity at attainable error levels.
}

{
This observation also qualifies our diagnostic. A smooth surrogate may recover the anchor ordering for reasons unrelated to how well it approximates $f$, so agreement with the anchor is only weak evidence of reliability. For example, $g_{lr}$ may correctly recover $a_{\text{bo}} > a_{\text{rs}}$ because its landscape matches the optimizer's inductive biases, rather than because it faithfully represents $f$.
This reinforces the asymmetry in Section~\ref{sec:intro}: failure to recover the anchor is evidence against a surrogate benchmark, whereas success may reflect either genuine fidelity or fortuitous alignment between the surrogate and the optimizer. Thus, without ground-truth rankings, trustworthy surrogate benchmarking requires considering both predictive error and landscape geometry; neither diagnostic is sufficient on its own.
}

\subsection{Practical Recommendations}
Our results suggest five practices for surrogate-based benchmarking of BBO algorithms.
\begin{itemize}
\item \textbf{Require agreement across surrogate families.} Since predictive and ranking fidelity are dissociable, no single surrogate's fidelity score certifies a benchmark. We recommend running the benchmark under at least one smooth surrogate such as a linear or kernel-based model and one piecewise-constant surrogate such as a tree ensemble, and treating a ranking as informative only where the two agree. In our collection $g_{lr}$ and $g_{gbr}$ agree on $a_{\text{bo}} > a_{\text{rs}}$ throughout P0 but diverge in P3, where surrogate quality is weakest. This check requires no ground-truth ranking and no new objective evaluations.
\item \textbf{Calibrate against a known ordering.} We recommend checking that a benchmark recovers an ordering that is well established under direct evaluation before using it to rank new algorithms, and the comparison of $a_{\text{bo}}$ with $a_{\text{rs}}$ is a cheap probe for this purpose. Since recovering the anchor is necessary but not sufficient, this probe rejects unreliable benchmarks rather than certifying reliable ones.
\item \textbf{Audit surrogate--optimizer compatibility.} A surrogate whose landscape matches the internal model of one optimizer gives that optimizer an advantage unrelated to the true objective. Excluding GP surrogates for a GP-based $a_{\text{bo}}$ addresses only the most direct case, since $g_{lr}$ favors $a_{\text{bo}}$ in every partition including those where it fits the objective poorly.
\item \textbf{Report rankings as conditional statements.} A surrogate ranking $\hat{\mathcal{R}}(p_{\mathrm{sg}})$ describes performance on $g^{\mathcal{D}_f}$ rather than on $f$, so we recommend reporting it together with the surrogate family, the training-set size and the fidelity regime.
\item \textbf{Withhold conclusions below about 30 samples.} High-fidelity surrogates trained on fewer than $30$ samples (P1) still yield less consistent rankings than those in P0, so a strong cross-validated $R^2$ does not make up for a small training set. In this regime we recommend restricting claims to rankings on which surrogate families agree or withholding algorithm-level conclusions. Pooling related trajectories into a single surrogate is another possible remedy, which we have not evaluated.
\end{itemize}

\section{Conclusion}
Surrogate-based benchmarking conclusions depend jointly on surrogate
model class and training-set size. Predictive and ranking fidelity are
dissociable: the best-generalizing family is not necessarily the one to most reliably recover
our diagnostic anchor. Cross-validated accuracy therefore needs to be
considered alongside landscape geometry and agreement across surrogate
families; passing the anchor test alone does not certify reliability.

A few limitations bound these conclusions. Fidelity and geometry are confounded
in our design: surrogate families differ simultaneously in accuracy and in the
smoothness of the landscapes they induce, so the linear-versus-tree contrast is
equally consistent with a purely geometric explanation. Separating them
requires surrogates matched on $R^2$ but differing in
smoothness, for example by varying kernel smoothness or tree depth while
holding cross-validated fidelity fixed. We study two optimizers on single-objective problems from one
industrial domain and exclude GP surrogates.
Other model architectures and industrial tasks may exhibit
different noise profiles or fidelity regimes. Production tuning also often
involves competing objectives, where surrogate biases may manifest
differently. Our single-objective analysis does not establish reliability
for such trade-offs. Finally, only $15$ of $585$
trajectories satisfy both our criteria while $83\%$ satisfy neither, a
filtering tension that is itself a finding: high-quality surrogates require
long trajectories, which are least available precisely where sample efficiency
matters most.

\bibliographystyle{plainnat}
\bibliography{ref}

\end{document}